%% file: main.tex
\documentclass[conference]{IEEEtran}
\IEEEoverridecommandlockouts

\usepackage{cite}
\usepackage{amsmath,amssymb,amsfonts}
\usepackage{algorithmic}
\usepackage{graphicx}
\usepackage{textcomp}
\usepackage{xcolor}
\usepackage{booktabs}
\usepackage{multirow}
\usepackage{makecell}
\usepackage{siunitx}
\usepackage{csquotes}
\usepackage{soul}
\usepackage{subcaption}
\usepackage{kotex}

\usepackage[hidelinks]{hyperref}

\usepackage[a4paper, total={184mm,239mm}]{geometry}
\def\BibTeX{{\rm B\kern-.05em{\sc i\kern-.025em b}\kern-.08em
    T\kern-.1667em\lower.7ex\hbox{E}\kern-.125emX}}
\begin{document}

\title{LibEnc: A Liberty-Native Inductive Encoder for AI-EDA Pipelines
\thanks{\textsuperscript{*}These authors contributed equally to this work.}}

\author{
\IEEEauthorblockN{
Jeongyeol Lee\textsuperscript{1,2,*},
Tae-Min Park\textsuperscript{2,*},
Sung-Hyuk Cho\textsuperscript{2},
Je-Woo Jang\textsuperscript{2},
Junyong Oh\textsuperscript{2}, and
Joon-Sung Yang\textsuperscript{2,3}
}
\IEEEauthorblockA{\textsuperscript{1}System LSI Division, Samsung Electronics, Hwaseong, Republic of Korea}
\IEEEauthorblockA{\textsuperscript{2}Dept. of Electrical Engineering, Yonsei University, Seoul, Republic of Korea}
\IEEEauthorblockA{\textsuperscript{3}Dept. of Systems Semiconductor Engineering, Yonsei University, Seoul, Republic of Korea\\
Email: jyeol.lee@samsung.com, \{p010613, sunghyuk.cho, jeus63, ohjy1121, js.yang\}@yonsei.ac.kr}
}

\maketitle

\begin{abstract}
Standard-cell information is increasingly used by AI-EDA frameworks, yet existing cell representations are tied to the task or the flow that produces them. As libraries evolve through Design-Technology Co-Optimization, updating a flow-supervised or transductive representation requires repeated design-flow execution or another round of training.
We present LibEnc, a self-supervised inductive encoder for combinational cells that follows Liberty's structure: the lookup tables of each pin are aggregated into a pin-level vector, and pin vectors are fused with the cell's function and static scalars into a fixed-size embedding. Once pretrained, the encoder remains frozen and embeds unseen cells and libraries through inference alone.
On a 28nm library, lightweight probes recover area, leakage, and delay more accurately from its frozen embeddings than from those of LLM baselines and the prior Liberty encoder, and the same encoder transfers without retraining to unseen 14nm and 7nm libraries while embedding a full library over 40$\times$ faster than the LLM baselines. In netlist-level PPA prediction, LibEnc gives the lowest error on area, arrival time, and total power both before and after a new $V_{th}$ variant enters the library, with neither the encoder nor the predictor retrained.
LibEnc therefore supplies cell embeddings that downstream models reuse as libraries evolve.
\end{abstract}


\input{sections/1_intro}
\input{sections/2_prelim}

\input{sections/3_method}

\input{sections/4_exp}
\input{sections/5_conclusion}

\clearpage
\bibliographystyle{IEEEtran}
\bibliography{references}

\end{document}

%% file: sections/1_intro.tex
\section{Introduction}

Standard cells are the basic building blocks of technology-mapped circuits, and their functional and electrical characteristics directly affect the achievable power, performance, and area (PPA). At advanced technology nodes, these characteristics are improved by co-optimizing process technology and cell libraries, a practice known as DTCO~\cite{dtco, moroz2020can, song20223nm, kim2025physical, wilcox2019design}. Because DTCO proceeds over repeated iterations, a library keeps changing within a technology generation, with changes ranging from localized cell additions to library-wide shifts, such as introducing new threshold-voltage ($V_{th}$) variants.

Standard-cell libraries are used by AI-EDA models for timing and power prediction, for optimization, and for circuit representation learning~\cite{park2026test, wang2025moss, fang2025nettag, cho2025machine, lu2021rl, liu2024maptune, fang2025circuitfusion, fang2024annotating}. Reading delay, power, and functional information from the library makes these models technology-aware, so their predictions reflect the electrical behavior of the actual cells, which the design flow would otherwise have to compute on every design iteration.

However, a library update with DTCO can degrade model accuracy since the model is trained on the previous library. Recovering that accuracy requires retraining on labels from the updated library.
In addition, for models trained with labels generated by the design flow~\cite{liu2024maptune, fang2025circuitfusion, fang2024annotating}, obtaining these labels requires running the design flow iteratively on the updated library. 
Every library update therefore puts a design-flow run back into the loop.

To remove the design flow from the update loop, recent work learns cell representations directly from Liberty. Lib2Vec~\cite{lib2vec}, for example, adopts a transductive formulation that assigns a separate trainable embedding to each cell. A DTCO iteration then leaves the affected cells with stale embeddings, and restoring them requires optimizing the embeddings again over the updated library. A downstream model already trained on the previous embeddings has no guarantee that the new ones remain compatible~\cite{hamilton2017inductive}.
To support library updates, embeddings instead need to be generated through inference, which calls for an inductive encoder, a function that maps any cell description to its embedding.

We propose LibEnc, an inductive Liberty encoder for combinational standard cells. LibEnc follows Liberty's arc-to-pin-to-cell hierarchy, aggregating the timing arcs of each pin into a pin vector and combining the pin vectors with the cell's Boolean function and its static attributes. Pretrained through masked autoencoding on Liberty descriptions alone, the encoder generates embeddings for unseen cells without retraining. The resulting embedding serves as a reusable representation interface for downstream AI-EDA models.

Our main contributions are as follows:
\begin{itemize}
    \item \textbf{Separation of embedding generation from downstream training.} We formulate cell-embedding generation as an inductive task, so that an updated library is handled by running inference on the new cells while the encoder and the downstream model both stay fixed.

    \item \textbf{Liberty-native masked autoencoder.} We develop LibEnc, which learns cell embeddings from Liberty alone by aggregating timing arcs at each pin and combining the pins with the Boolean function and cell-level attributes.

    \item \textbf{Cross-technology encoder reuse.} We transfer an encoder pretrained on a 28nm library to 14nm and 7nm libraries without updating the encoder weights, refitting only the lightweight probe, and reach 7.87\% average probing error on 7nm against 37.56\% for the best LLM baseline.

    \item \textbf{Downstream stability under library evolution.} After a $V_{th}$ variant is added to the library, a PPA predictor that consumes LibEnc embeddings gives the lowest error on area, arrival time, and total power without retraining.
    
\end{itemize}

%% file: sections/2_prelim.tex
\section{Background and Related Work}

\subsection{Standard-Cell Library and Liberty Models}
\label{sec:std_background}

\begin{figure}[t]
    \centering
    \includegraphics[width=\linewidth]{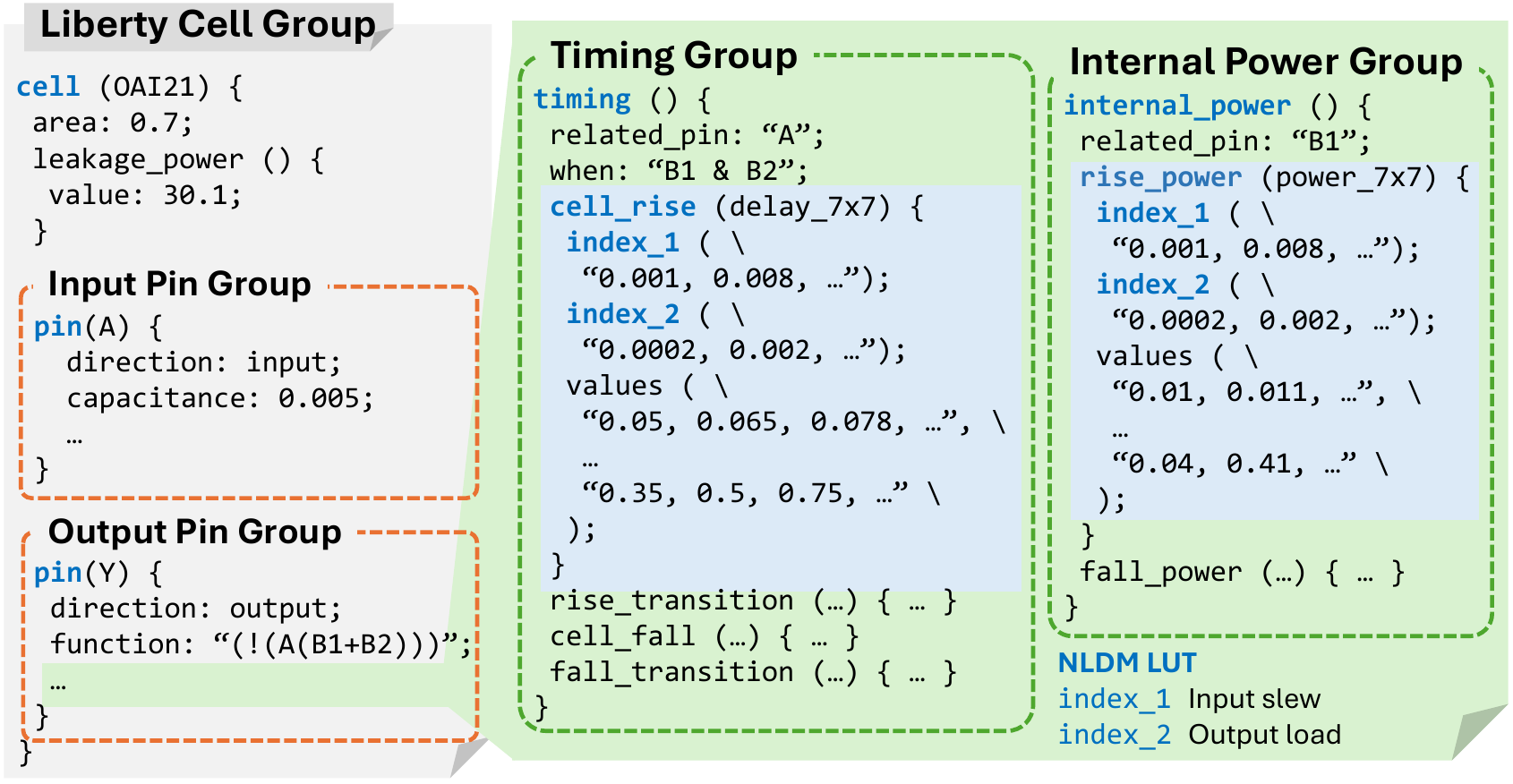}
    \caption{Liberty description of an \texttt{OAI21} cell.}
    \label{fig:liberty}
    \vspace{-5pt}
\end{figure}

Liberty describes a standard-cell library as nested groups (Fig.~\ref{fig:liberty})~\cite{synopsys-liberty-2013-03}. A \texttt{cell} group holds the attributes that apply to the whole cell, such as area and leakage power, and contains one \texttt{pin} group per pin. An input \texttt{pin} group declares attributes such as capacitance, whereas an output \texttt{pin} group declares its function and contains the \texttt{timing} groups that describe how the output responds to each input. Each \texttt{timing} group is one timing arc: it names its source pin through \texttt{related\_pin} and gives a \texttt{when} attribute that specifies the logic values of the remaining inputs for that arc.
An output \texttt{pin} group also holds \texttt{internal\_power} groups, which carry the same \texttt{related\_pin} and \texttt{when} attributes, so the switching energy of an arc is described separately from its delay.
The number of arcs under a pin therefore follows the cell's function, and the nesting of \texttt{cell}, \texttt{pin}, and \texttt{timing} groups gives the arc-to-pin-to-cell hierarchy that a cell encoder must accommodate.

The behavior inside each \texttt{timing} group depends on the delay model used in characterization, of which two are in common use. In the Non-Linear Delay Model (NLDM), a \texttt{timing} group carries delay and output-transition lookup tables (LUTs) indexed by input transition time and output capacitance, and the matching \texttt{internal\_power} group carries the switching-energy table on the same index grid. The Composite Current Source (CCS) model instead stores the driver waveform as current over time, from which delay and transition follow only after simulation. NLDM therefore states the electrical characteristics of a cell directly, and LibEnc targets NLDM tables.

\subsection{Inductive Encoding and Masked Autoencoders}
\label{sec:mae}
A cell embedding has to meet two requirements. Since libraries evolve, it should be obtainable for cells that did not exist when the encoder was trained, and it should be produced without supervision from design-flow outcomes. The first requirement separates two families of approaches, and the second concerns how the encoder is trained.

A \textit{transductive} approach directly optimizes a separate embedding for each cell observed during training. Although the learned vectors can be reused within the original library, a new cell has no representation, and a modified cell keeps a stale one, until its embedding is created or re-optimized. An \textit{inductive} encoder instead learns a shared mapping from a cell description to an embedding, so the same encoder can process an unseen or modified cell directly from its input attributes. The distinction matters for standard-cell libraries, whose contents and characterized properties evolve across DTCO iterations.

A masked autoencoder (MAE) addresses the second requirement by reconstructing the input description itself, so the encoder can be trained without executing an EDA flow or collecting its outcomes as labels~\cite{he2022masked}. During training, a subset of the input attributes is hidden, and the encoder must produce a latent vector from which a small decoder reconstructs them. Since the decoder is discarded afterwards, the information has to reside in the embedding itself, which ties functional, static, and dynamic properties together rather than favoring one prediction target.

\subsection{Prior Approaches to Library Encoding}
Recent AI-EDA studies exploit Liberty-derived standard-cell information as an explicit input to improve optimization and prediction quality~\cite{wang2025moss, fang2025nettag, lu2021rl, cho2025machine, liu2024maptune, fang2024annotating, fang2025circuitfusion}. From a library-centric perspective, prior works can be broadly grouped into three categories: text embedding~\cite{wang2025moss, fang2025nettag}, handcrafted descriptors~\cite{lu2021rl, cho2025machine}, and indirect learning through design-flow-derived supervision~\cite{liu2024maptune, fang2024annotating, fang2025circuitfusion}.

\textbf{Text-based approaches} serialize cell or circuit descriptions and process them with language models~\cite{wang2025moss, fang2025nettag}. Their encoders are inductive and can process unseen text inputs, but serialization flattens the arc-to-pin-to-cell hierarchy into a token sequence, leaving the encoder to recover which arcs belong to which pin. Their large representation and inference costs can also make repeated library-wide encoding expensive.
\textbf{Handcrafted approaches} use a small set of attributes, such as area, leakage, capacitance, or representative delay values~\cite{lu2021rl, cho2025machine}. They are compact and effective when the relevant properties are known, but the feature interface is task-specific and may need to be revised when a new target requires information that was not selected.
\textbf{Indirect learning approaches} learn cell or circuit representations from synthesis, implementation, or optimization outcomes~\cite{liu2024maptune, fang2024annotating, fang2025circuitfusion}. Such supervision captures design context, but couples representation learning to a particular EDA flow. Updating the representation may therefore require additional tool execution and labeled outcomes.

Lib2Vec~\cite{lib2vec} encodes Liberty directly, which requires handling the number of pins and the number of arcs per pin that vary across cells. Lib2Vec turns the variable structure into queries, each asking for the value the Liberty tables hold at one pin under one condition. A per-cell embedding vector is then trained to answer the queries. The vector therefore carries the structure that the queries encode, but the formulation is transductive, so a cell added or modified by DTCO has no valid embedding until another round of optimization.

%% file: sections/3_method.tex
\section{LibEnc Framework}

Building an inductive encoder that consumes Liberty directly, without relying on design-flow supervision, raises a representation question: how to handle attributes of varying size across cells and pins. Input-pin count and arc count per pin both differ across cells, yet the encoder must map these variable-size attributes to a single fixed-size embedding.

LibEnc builds the representation from Liberty in three stages and trains the encoder with a single objective. Data pre-processing (Section~\ref{sec:pre}) reorganizes the LUTs into a pin-centric structure and converts the cell's Boolean function into a canonical Logic Signature. Attention then reduces the variable-length information to fixed-size vectors, first aggregating the arcs of each pin (Section~\ref{sec:pin_aggr}) and then fusing the dynamic, functional, and static modalities into a single cell embedding (Section~\ref{sec:fusion}). Training uses a masked autoencoding objective (Section~\ref{sec:self}), through which the encoder learns the relationships among these attributes from Liberty alone, without external labels or design-flow execution.

\subsection{Data Pre-processing}
\label{sec:pre}
\subsubsection{LUT Grouping}
\label{sec:pre_elec_physic}
\begin{figure}
    \centering
    \includegraphics[width=\linewidth]{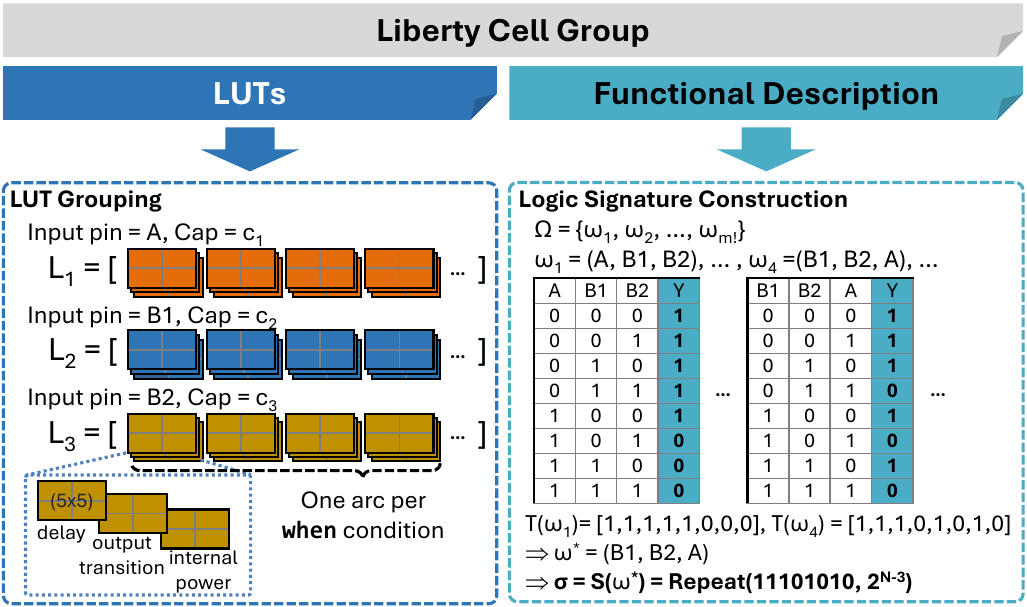}
    \caption{Data pre-processing of an \texttt{OAI21} cell.}
    \label{fig:preprocessing}
    \vspace{-5pt}
\end{figure}
Liberty's arc-centric organization is convenient for EDA tools, which query a single arc under a given condition, but it leaves the relationship between static and dynamic pin properties implicit: an input pin's capacitance is declared on that pin, whereas the tables that pin governs are scattered across arc objects and tied back to it only through \texttt{related\_pin} references.

LibEnc instead regroups the tables by the (output pin, input pin) pair each arc connects, so that a pin directly owns its capacitance together with the arcs it drives toward a given output (Fig.~\ref{fig:preprocessing}, left). This makes the pin-level correspondence between static and dynamic properties explicit in the input structure. Since index grids differ across drive-strength variants, all tables are resampled onto a common logarithmic grid.

\subsubsection{Logic Signature Construction}
\label{sec:pre_logic}
Conventional functional representations (e.g., truth tables) vary with pin count and input-pin ordering, so cells that implement the same Boolean function receive different encodings.
To address this, LibEnc introduces the \textit{Logic Signature} $\sigma$, a permutation-canonical truth table of fixed length that identifies a Boolean output function up to input ordering.

The construction proceeds in two steps that remove the two sources of variation.
To remove the dependence on pin count, the truth table $T(\omega)$ of an output function of $m$ inputs, counting only the inputs the function depends on, is listed under a pin ordering $\omega$ and extended from $2^m$ entries to a fixed length of $2^N$ by repetition, where $N$ is at least the largest input-pin count in the library:
\begin{equation}
    S(\omega)=Repeat(T(\omega),\; 2^{N-m}).
\end{equation}

To remove the dependence on ordering, we enumerate all orderings $\Omega$ and keep the lexicographically smallest sequence:
\begin{equation}
    \label{eq:order}
    \omega^* = \operatorname*{arg\,min}_{\omega \in \Omega} S(\omega), \qquad \mathbf{\sigma} = S(\omega^*).
\end{equation}

A cell with several outputs has one signature $\sigma_o$ per output $o$.
Fig.~\ref{fig:preprocessing} shows the construction for an OAI21 cell, where the ordering $(B1, B2, A)$ yields the lexicographically smallest sequence among the six candidates.
Since standard cells have small fan-in, the enumeration in Eq.~\ref{eq:order} is inexpensive and is performed once per cell offline.

\begin{figure*}
    \centering
    \begin{minipage}{0.85\linewidth}
        \centering
        \includegraphics[width=\linewidth]{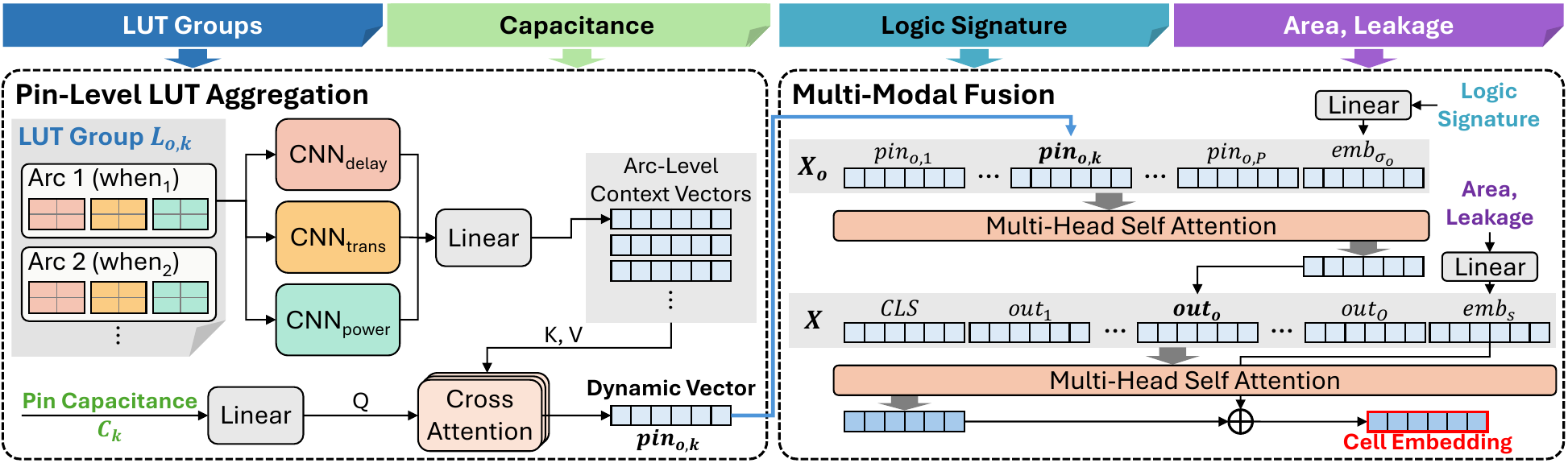}
        \caption{LibEnc encoder: pin-level aggregation of arcs by cross-attention (left) and two-stage multi-modal fusion into the cell embedding (right).}
        \label{fig:model_arch}
    \end{minipage}
    \vspace{-5pt}
\end{figure*}
\subsection{Pin-Level LUT Aggregation}
\label{sec:pin_aggr}
After grouping, each (output pin, input pin) pair is associated with a variable number of timing arcs depending on its \texttt{when} conditions. Since this number differs across pairs and cells, a fixed-size architecture cannot consume the arcs directly, and truncating them would discard timing behavior. LibEnc therefore aggregates them with cross-attention (Fig.~\ref{fig:model_arch}, left), which combines two sets of representations by selecting, for each query, the parts of the other set that are relevant to it. The keys and values are arc-level context vectors: since delay, output transition, and internal power differ in how they vary, each table type is encoded by a separate CNN, and the three outputs are fused by a linear layer into one vector per arc.

The query is the input capacitance of the pin being aggregated. Input capacitance scales with device width, so the query indicates the load range over which a pin's tables are informative. The resulting embedding $pin_{o,k}$ is a single $d_\mathrm{model}$-dimensional vector summarizing the behavior of input pin $k$ toward output pin $o$.

\subsection{Multi-Modal Fusion for Cell Embedding}
\label{sec:fusion}

Pin vectors describe how each input drives an output, but a cell is characterized by the function those pins jointly implement and by cell-wide attributes such as area and leakage.
Fusion therefore proceeds in two stages of multi-head self-attention, first over the pins of each output, then over the outputs of the cell (Fig.~\ref{fig:model_arch}, right).

At the output level, the $P$ input pin vectors of output $o$ are fused with $\mathrm{emb}_{\sigma_o}$, a linear embedding of that output's Logic Signature, as $X_o=[\mathrm{emb}_{\sigma_o}, \mathit{pin_{o,1}, \dots, \mathit{pin_{o,P}}}]$. The signature token serves as the aggregation slot: its attention output, denoted $\mathit{out}_o$, is the summary of output pin $o$. The signature is chosen as the slot because cells implementing the same function carry the same signature, so their summaries start from the same token.

At the cell level, the $O$ output vectors are fused with a learnable $CLS$ token and $\mathrm{emb}_s$, a linear embedding of the cell-wide scalars, as $X=[CLS, \mathrm{emb}_s, \mathit{out}_1, \dots, \mathit{out}_O]$. The $CLS$ output is added to $\mathrm{emb}_s$ through a residual connection to form the cell embedding, keeping the static attributes directly recoverable. Since $P$ and $O$ vary across cells, both levels are padded to fixed maxima and masked.

\subsection{Masked Autoencoding Objective}
\label{sec:self}
The MAE objective lets LibEnc learn the correlations among cell attributes directly from Liberty. Since Liberty attributes differ in redundancy, the masking probability is set per attribute type: high-dimensional entries with internal redundancy, namely the lookup tables and the output Logic Signatures, are masked with probability 0.75. Scalars such as area, leakage, and input-pin capacitance are masked with probability 0.15: each carries a single value, and masking them too often removes the context needed to reconstruct the rest.

Following the asymmetric MAE design, reconstruction is performed by a small MLP decoder that is discarded after training. For the tables, the target is the mean table of each masked group: since the number of arcs per pin varies across cells, per-arc targets would need a decoder that adapts to arc count, whereas the mean gives every pin a single target of fixed shape.
The embedding thus summarizes a pin's arcs collectively. The loss is the mean squared logarithmic error between decoder outputs and original inputs, since properties such as leakage span several orders of magnitude and a few large-magnitude cells would otherwise dominate the gradients.


%% file: sections/4_exp.tex
\section{Experimental Results}
\label{sec:exp}

A cell embedding is useful when it carries information that a downstream model can readily access, remains valid as the library evolves, and is cheap enough to regenerate whenever the library changes.
We therefore first characterize the embedding itself along three axes: whether the embedding still carries the properties of a cell whose Boolean function never appears in pretraining (Section~\ref{sec:probe}), whether the same encoder holds at a technology node it has never seen (Section~\ref{sec:transfer}), and whether regenerating a library is cheap enough to do on every library update (Section~\ref{sec:cost}).
We then place the frozen embeddings in an independent netlist-level PPA prediction framework (Section~\ref{sec:ppa}).

\subsection{Experimental Settings}
\label{sec:exp_setup}
\paragraph{Datasets and Splits}
Experiments use three libraries: a commercial 28nm (3,150 cells), SAED 14nm~\cite{saed14nm} (3,688 cells), and the ASAP7 7nm~\cite{clark2016asap7} (808 cells). Every inductive encoder is pretrained on the 28nm library alone, under a class-disjoint split at the Logic Signature level (70\%/15\%/15\%), so the 28nm test set holds Boolean functions the encoder never sees. Lib2Vec assigns a vector per cell and cannot be held out this way, so it is optimized over whichever library it is evaluated on. The 14nm and 7nm libraries are never used for pretraining and serve only as unseen technology nodes. For Logic Signature construction, the input width is set to $N=12$.

\paragraph{Baseline Models}
We compare against two categories of baselines: Lib2Vec~\cite{lib2vec} as the only prior Liberty-native encoder, and two open-source LLM baselines, Qwen2.5-Coder-7B (Qwen)~\cite{hui2024qwen2} and Yi-Coder-9B-Chat (Yi)~\cite{young2024yi}.
For consistency with LibEnc, both LLMs are domain-adapted via low-rank adaptation (LoRA)~\cite{hu2022lora} on the same 28nm train split, using a next-token prediction objective on raw Liberty text.
Each Liberty cell group is used as raw text input, and the final-layer hidden states are mean-pooled over non-padding tokens and L2-normalized to obtain a cell embedding of the model's hidden size.

\paragraph{Implementation Details}
Each table CNN has two 3×3 convolutional layers (16 and 32 channels, ReLU) followed by a linear layer to $d_\mathrm{model} = 256$. The cross-attention and both self-attention stages use eight heads.
The MLP decoder contains one hidden layer with 256 neurons and uses ReLU activation.
The model is trained for 4000 epochs with AdamW (learning rate $1\times10^{-4}$), batch size 1024. 
All experiments are conducted on a single RTX 4090 with an Intel Xeon Gold CPU.

\subsection{Frozen-Embedding Property Probing}
\label{sec:probe}
We first evaluate whether representative PPA-related properties remain accessible from the frozen cell embedding of a cell whose Boolean function does not appear in pretraining. For a controlled comparison, all embeddings are evaluated using the same lightweight probe.
The probe input depends on the target property. For static properties (area and leakage), the probe takes only the cell embedding.
For delay, the probe additionally takes a condition vector including the timing arc, input slew, and output load, with 100 conditions sampled per pin. This probe tests whether a single arc can be read back from the embedding. Probes are evaluated on the test set, whose Logic Signatures are unseen in pretraining.

Table~\ref{tab:intrinsic} evaluates how readily representative cell properties can be recovered from each frozen embedding. In addition to prior text- and Liberty-based approaches, we introduce two controlled MAE baselines that use the same input modalities, MAE objective, embedding dimension, and probe protocol as LibEnc. The MLP baseline independently embeds and pools the input modalities, and the GNN baseline represents the arc-to-pin-to-cell hierarchy using mean aggregation.

\input{tables/electrical_and_physical}

\input{tables/transfer_electrical_and_physical}

\input{tables/model_cost}

LibEnc reaches \textbf{10.23\%} average MAPE, ahead of every baseline on all three properties. Against Yi, the best LLM baseline, the average error drops by 13.0 points while the embedding is 16$\times$ smaller. Lib2Vec recovers delay at 23.76\% but leaves area and leakage above 40\%, even with the scalar attributes supplied as input.
The two controlled encoders share LibEnc's input and objective, yet trail even the LLM baselines on average. GNN-MAE also shares the arc-to-pin-to-cell hierarchy, so the gain lies in how each level is aggregated and fused rather than in the hierarchy itself.

Two ablations show how each component contributes to the three properties. Replacing the pin-capacitance query with self-attention (self) raises leakage error from 11.26\% to 15.09\% and delay error from 16.40\% to 17.79\%, which suggests that the query informs the leakage readout as well as the delay readout. Removing the scalar residual (no residual) raises area and delay error while leakage error holds. Area therefore depends on the residual path, while leakage remains recoverable from the attention output, and the loss on delay suggests that the delay and leakage readouts share that output.


\subsection{Cross-Technology Encoder Transfer}
\label{sec:transfer}
We next evaluate whether a pretrained encoder can be reused when the standard-cell library and technology node change.
After pretraining on the 28nm library, each inductive encoder is frozen and generates embeddings for unseen cells in the 14nm and 7nm libraries.
For each target library, we train only the same lightweight probe architecture used in Section~\ref{sec:probe}, so this experiment isolates the transferability of the encoder itself.
Lib2Vec is omitted because it cannot embed unseen cells without optimizing new per-cell parameters.

Table~\ref{tab:intrinsic_transfer} reports property-probing MAPE on the two target libraries.
Since cell distributions and splits differ across libraries, the values are not directly comparable to Table~\ref{tab:intrinsic}. The relevant comparison is between encoders on the same target library.
On 14nm, LibEnc lowers the average MAPE by 8.1 points relative to Yi; on 7nm the gap widens to 29.7 points, driven mainly by leakage, where the reduction exceeds 70 points.
The mapping learned on 28nm therefore produces usable embeddings at technology nodes it never sees.

\subsection{Computational Efficiency}
\label{sec:cost}

The cost of a library update also determines whether an encoder is usable in practice.
We therefore compare both inference and training time on the same hardware.

Table~\ref{tab:cost} reports the cost on the 28nm library. LibEnc trains in \textbf{2 hours}, \textbf{8.5}$\times$ faster than Yi, and embeds all 3150 cells in \textbf{23 seconds}, over \textbf{40}$\times$ faster than both LLM baselines, reflecting its lighter architecture. Logic Signature construction runs once per cell offline and takes 0.3 s for the whole library, so the canonical form costs nothing at update time. The smaller embedding (256 vs. 3584 and 4096) further shrinks the input layer of every downstream model.
Lib2Vec has no inference phase: representing a new cell requires an additional optimization step whose cost depends on the update procedure.
Since LibEnc's encoder stays frozen, a newly characterized cell costs a single forward pass, well under 10~ms on average.

\input{tables/ppa}
\subsection{Netlist-Level PPA Prediction}
\label{sec:ppa}

Consider a PPA predictor trained while the library offers only LVT and RVT cells. DTCO then adds an HVT variant, and the re-mapped designs contain cells the predictor has never seen. We stage this with the 28nm library. The predictor is trained on designs mapped with the 2,102 LVT and RVT cells (subset library $\mathcal{A}$) and evaluated on the same designs re-mapped after 1,048 HVT cells are added (full library $\mathcal{B}$), where HVT cells account for 35.0\% of combinational instances on average. Since the predictor sees a cell only through its per-cell feature vector, the experiment measures how well each representation describes the added cells to a predictor that is never retrained.

The 1,860 OpenRTLSet~\cite{wang2025openrtlset} designs are mapped with Yosys~\cite{wolf2013yosys} and split 1,529/193/138 by design. Arrival time and total power labels are obtained from OpenSTA~\cite{opensta} at the node level and the design level, respectively; area labels are the design-level sums of the mapped cells' Liberty values.
The predictor is a five-layer message-passing GNN that updates nodes in topological order along fan-in edges.
It sees every node through the same structural inputs (in/out degree, node kind, and topological level); 
the seven configurations differ only in the per-cell vector fused into these inputs by a learned gate at the input layer. The per-cell vector is either empty, a set of 18 handcrafted (HC) descriptors covering area, leakage, drive strength, capacitance, and summary statistics of the delay, transition, and internal power tables, or an embedding from Yi, Lib2Vec, MLP-MAE, GNN-MAE, or LibEnc.
Sequential cells lie outside the encoder's scope and are mapped from the training library in both flows.
All encoders are trained on $\mathcal{A}$ alone, except Lib2Vec, which is optimized once on $\mathcal{B}$ since re-optimizing a transductive encoder can shift its coordinates~\cite{hamilton2017inductive}.

Table~\ref{tab:ppa2} compares the seven configurations under identical hyperparameters. LibEnc gives the lowest error on every target and on both libraries. Area degrades little for every representation except Lib2Vec, and LibEnc holds the lowest error both before and after the update. Arrival time degrades for all of them, and LibEnc degrades least, at 1.31 points against more than 2.4 for the other learned representations.

Total power, where HVT leakage lies two orders of magnitude below LVT leakage, separates them furthest. HC nearly triples its error after the update. Lib2Vec collapses although the HVT vectors are optimized on $\mathcal{B}$.
The two controlled encoders also hold their error across the update, but stay at least 8 points above LibEnc on both libraries.
LibEnc reaches \textbf{21.05\%} after the update, and its spread across seeds stays at 2.24 points.

\begin{figure}
    \centering
    \begin{minipage}{1.0\linewidth}
        \centering
        \includegraphics[width=\linewidth]{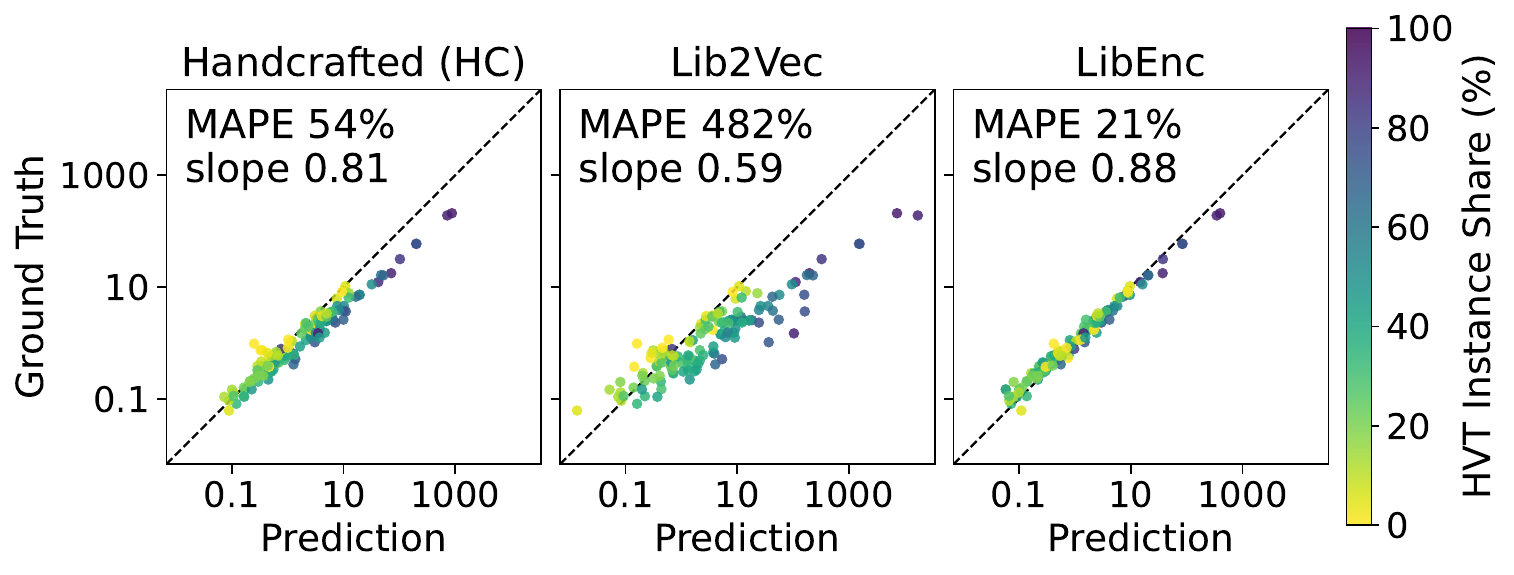}
        \caption{Total power prediction on library $\mathcal{B}$, with each test design colored by its share of HVT instances. Both axes are logarithmic, and slopes are fitted to true against predicted power.}
        \label{fig:ppa_verbose}
    \end{minipage}
    \vspace{-5pt}
\end{figure}

Fig.~\ref{fig:ppa_verbose} breaks the total-power result down by HVT share on axes that span four decades, where a visible offset from the diagonal already means a multiplicative error. Lib2Vec overpredicts more as the HVT share grows, and its fitted slope falls to 0.59. HC misses the designs that combine a high HVT share with high total power, whereas LibEnc stays close to the diagonal across the whole range.

%% file: tables/electrical_and_physical.tex
\begin{table}[t]
  \centering
  \caption{Frozen-embedding probing on the 28nm library (MAPE \%, lower is better). Controlled MAE encoders share LibEnc's inputs and objective. Ablations drop the pin-capacitance query (self) or the residual connection from the scalar embedding (no residual).}
  \vspace{-5pt}
  \label{tab:intrinsic}

  \footnotesize
  \setlength{\tabcolsep}{5pt}

  \begin{tabular}{@{}lcrrrr@{}}
    \toprule
    \multicolumn{2}{c}{} &
    \multicolumn{4}{c}{MAPE (\%)} \\
    \cmidrule(lr){3-6}
    Model & $d_{\mathrm{model}}$
          & Area & Leakage & Delay & Average \\
    \midrule

    \multicolumn{6}{@{}l}{\textit{Text-based and prior Liberty encoders}} \\
    Qwen2.5-Coder-7B
      & 3584 & 18.03 & 31.06 & 33.97 & 27.68 \\

    Yi-Coder-9B-Chat
      & 4096 & 15.20 & 26.15 & 28.38 & 23.25 \\

    Lib2Vec~\cite{lib2vec}$^{\dagger}$
      & 256 & -- & -- & 28.31 & -- \\

    Lib2Vec (scalar)$^{\dagger}$
      & 256 & 41.14 & 74.64 & 23.76 & 46.52 \\

    \midrule
    \multicolumn{6}{@{}l}{\textit{Architecture-controlled MAE encoders}} \\
    MLP-MAE
      & 256 & 27.34 & 76.97 & 20.38 & 41.56 \\

    GNN-MAE
      & 256 & 12.39 & 82.00 & 19.42 & 37.94 \\


    \midrule
    \multicolumn{6}{@{}l}{\textit{LibEnc and its ablation}} \\

    LibEnc (self)
      & 256 & 3.30 & 15.09 & 17.79 & 12.06 \\

    LibEnc (no residual)
      & 256 & 19.69 & 11.45 & 24.78 & 18.64 \\

    \textbf{LibEnc}
      & \textbf{256}
      & \textbf{3.01}
      & \textbf{11.26}
      & \textbf{16.40}
      & \textbf{10.23} \\

    \bottomrule
  \end{tabular}

  \begin{minipage}{1.0\linewidth}
    \footnotesize
    $^\dagger$ Lib2Vec is transductive and does not support held-out
    split-based evaluation. Its MAPE is computed on the full 28nm library.
    Lib2Vec (scalar) additionally incorporates scalar cell properties.
  \end{minipage}
  
  \vspace{-5pt}
\end{table}

%% file: tables/transfer_electrical_and_physical.tex
\begin{table}[t]
  \centering
  \caption{
    Cross-technology transfer of encoders frozen after 28nm training (MAPE \%, lower is better). Only the lightweight probe is refitted on each target library.
  }
  \vspace{-4pt}
  \label{tab:intrinsic_transfer}


  \begin{tabular}{@{}llrrrr@{}}
    \toprule
    Target
      & Model
      & Area
      & Leakage
      & Delay
      & Average \\
    \midrule

    \multirow{5}{*}{14nm}
      & Qwen2.5-Coder-7B
      & 9.00
      & 18.43
      & 10.42
      & 12.62 \\

      & Yi-Coder-9B-Chat
      & 8.30
      & 17.20
      & 10.10
      & 11.87 \\

      & MLP-MAE
      & 18.21
      & 27.17
      & 22.21
      & 22.53 \\

      & GNN-MAE
      & 13.50
      & 27.59
      & 31.34
      & 24.14 \\



      & \textbf{LibEnc}
      & \textbf{0.67}
      & \textbf{3.50}
      & \textbf{7.11}
      & \textbf{3.76} \\

    \midrule

    \multirow{5}{*}{7nm}
      & Qwen2.5-Coder-7B
      & 14.12
      & 85.60
      & 24.64
      & 41.45 \\

      & Yi-Coder-9B-Chat
      & 8.50
      & 82.80
      & 21.38
      & 37.56 \\

      & MLP-MAE
      & 16.10
      & 38.25
      & 24.70
      & 26.35 \\

      & GNN-MAE
      & 14.74
      & 47.86
      & 157.39
      & 73.33 \\


      & \textbf{LibEnc}
      & \textbf{0.75}
      & \textbf{10.66}
      & \textbf{12.17}
      & \textbf{7.87} \\

    \bottomrule
  \end{tabular}

  \vspace{-5pt}
\end{table}

%% file: tables/model_cost.tex

\begin{table}[t]
  \centering
  \caption{Cost of producing and maintaining cell embeddings for the 28nm library (3150 cells). Pretraining (LoRA for the LLMs) is a one-time cost.}
  \label{tab:cost}
  
  \begin{tabular}{@{}lccc@{}}
    \toprule
    \multicolumn{1}{c}{Model} & $d_\mathrm{model}$ & Pretrain & Full library \\
    \midrule
    
    Qwen2.5-Coder-7B & 3584 & 15 h & 946 s \\
    Yi-Coder-9B-Chat & 4096 & 17 h & 979 s \\
    Lib2Vec~\cite{lib2vec} & 256 & 24 h & --$^\dagger$ \\
    \textbf{LibEnc} & 256 & 2 h & 23 s \\
    
    \bottomrule

    
  \end{tabular}
  
  \begin{minipage}{1.0\linewidth}
    \footnotesize
    $\dagger$ Lib2Vec has no separate inference phase due to its transductive formulation. \\
  \end{minipage}
  
  \vspace{-12pt}
\end{table}

%% file: tables/ppa.tex
\begin{table}[t]
  \centering
  \caption{Netlist-level PPA prediction under library evolution. A GNN trained on the subset library $\mathcal{A}$ is evaluated on $\mathcal{A}$ and the full library $\mathcal{B}$ without retraining. Encoders are trained on $\mathcal{A}$ alone. MAPE (\%) over five seeds, mean $\pm$ standard deviation, lower is better.}
  \label{tab:ppa2}
  \newcommand{\sd}[1]{{\scriptsize$\pm$#1}}
  \begin{tabular}{@{}l cc cc cc@{}}
    \toprule
    & \multicolumn{2}{c}{Area} & \multicolumn{2}{c}{Arrival} & \multicolumn{2}{c}{Total Power} \\
    \cmidrule(lr){2-3}\cmidrule(lr){4-5}\cmidrule(lr){6-7}
    \multicolumn{1}{c}{Cell feature} & $\mathcal{A}$ & $\mathcal{B}$ & $\mathcal{A}$ & $\mathcal{B}$ & $\mathcal{A}$ & $\mathcal{B}$ \\
    \midrule
    \multirow{2}{*}{Structure}
      & 9.62 & 9.46 & 9.38 & 12.18 & 35.94 & 37.60 \\
      & \sd{0.62} & \sd{0.61} & \sd{0.86} & \sd{0.22} & \sd{6.52} & \sd{6.67} \\
    \addlinespace[2pt]
    \multirow{2}{*}{Handcrafted (HC)}
      & 6.72 & 7.09 & 6.84 & 8.20 & 20.17 & 53.88 \\
      & \sd{0.24} & \sd{0.32} & \sd{0.25} & \sd{0.30} & \sd{1.89} & \sd{9.02} \\
    \addlinespace[2pt]
    \multirow{2}{*}{Yi-Coder-9B-Chat}
      & 4.81 & 5.66 & 8.75 & 11.52 & 23.80 & 24.81 \\
      & \sd{0.21} & \sd{0.51} & \sd{0.58} & \sd{0.45} & \sd{5.09} & \sd{4.92} \\
    \addlinespace[2pt]
    \multirow{2}{*}{Lib2Vec$^\dagger$}
      & 4.10 & 9.40 & 6.22 & 10.65 & 38.78 & 482.35 \\
      & \sd{0.72} & \sd{1.08} & \sd{0.24} & \sd{0.70} & \sd{6.07} & \sd{224.17} \\
    \addlinespace[2pt]
    \multirow{2}{*}{MLP-MAE}
      & 4.80 & 4.87 & 6.78 & 9.26 & 38.68 & 41.28 \\
      & \sd{0.26} & \sd{0.22} & \sd{0.17} & \sd{0.28} & \sd{9.95} & \sd{11.36} \\
    \addlinespace[2pt]
    \multirow{2}{*}{GNN-MAE}
      & 4.79 & 5.11 & 6.78 & 9.80 & 28.59 & 29.39 \\
      & \sd{0.22} & \sd{0.32} & \sd{0.17} & \sd{0.23} & \sd{1.65} & \sd{1.77} \\
    \addlinespace[2pt]
    \multirow{2}{*}{\textbf{LibEnc}}
      & \textbf{3.35} & \textbf{3.59} & \textbf{6.19} & \textbf{7.50} & \textbf{18.82} & \textbf{21.05} \\
      & \sd{0.21} & \sd{0.31} & \sd{0.15} & \sd{0.19} & \sd{1.45} & \sd{2.24} \\
    \bottomrule
  \end{tabular}
  \begin{minipage}{1.0\linewidth}
    \footnotesize
    $^\dagger$ Lib2Vec here is the scalar variant. It is transductive, so re-optimizing it for the added cells can shift its coordinates~\cite{hamilton2017inductive}, and it is optimized once on $\mathcal{B}$.
  \end{minipage}
  \vspace{-5pt}
\end{table}

%% file: sections/5_conclusion.tex
\section{Conclusion}
Standard-cell libraries evolve continuously through DTCO, yet many AI-EDA models tie cell features to the task or the flow that produces them, so a library change may require another round of training or another pass through the design flow.
LibEnc loosens the coupling by generating cell embeddings directly from Liberty with an inductive encoder that stays fixed after pretraining.
Probing shows that its Liberty-native aggregation makes cell information more accessible than architecture-controlled alternatives, and the same encoder re-embeds unseen 14nm and 7nm libraries in seconds without any update.
In netlist-level PPA prediction, the resulting features give the lowest error on area, arrival time, and total power after a new $V_{th}$ variant is added.
Cell representation can thus serve as a reusable interface that is obtained by inference rather than retrained per task or per library update. We expect this interface to extend to other library-aware problems.